\documentclass[conference]{IEEEtran}
\IEEEoverridecommandlockouts
\usepackage{cite}
\usepackage{amsmath,amssymb,amsfonts}
\usepackage{algorithmic}
\usepackage{graphicx}
\usepackage{textcomp}
\usepackage{xcolor}
\usepackage{multirow}
\def\BibTeX{{\rm B\kern-.05em{\sc i\kern-.025em b}\kern-.08em
    T\kern-.1667em\lower.7ex\hbox{E}\kern-.125emX}}

\makeatletter
\newcommand{\linebreakand}{%
  \end{@IEEEauthorhalign}
  \hfill\mbox{}\par
  \mbox{}\hfill\begin{@IEEEauthorhalign}
}
\makeatother

\title{
Adaptive Traffic Signal Control at the Pingit Intersection: A Comparative Study of Deep Q-Network and Deep Deterministic Policy Gradient Methods 
}

\author{
\IEEEauthorblockN{Muchammad Daniyal Kautsar}
\IEEEauthorblockA{\textit{Department of Electrical and} \\
\textit{Information Engineering}\\
\textit{Universitas Gadjah Mada}\\
Yogyakarta, Indonesia \\
muchammad.daniyal.kautsar@mail.ugm.ac.id}
\and
\IEEEauthorblockN{Ridwan Akmal}
\IEEEauthorblockA{\textit{Department of Electrical} \\
\textit{Engineering and Informatics}\\
\textit{Universitas Gadjah Mada}\\
Yogyakarta, Indonesia \\
ridwan.akmal0202@mail.ugm.ac.id}
\and
\IEEEauthorblockN{William Hilmy Susatyo}
\IEEEauthorblockA{\textit{Department of Computer Science} \\
\textit{and Electronics}\\
\textit{Universitas Gadjah Mada}\\
Yogyakarta, Indonesia \\
william.hilmy.susatyo@mail.ugm.ac.id}
\linebreakand
\IEEEauthorblockN{Putu Annand Kurnia Iswari}
\IEEEauthorblockA{\textit{Department of Computer Science} \\
\textit{and Electronics}\\
\textit{Universitas Gadjah Mada}\\
Yogyakarta, Indonesia \\
putu.annand.i@mail.ugm.ac.id}
\and
\IEEEauthorblockN{Syukron Abu Ishaq Alfarozi}
\IEEEauthorblockA{\textit{Department of Electrical and} \\
\textit{Information Engineering}\\
\textit{Universitas Gadjah Mada}\\
Yogyakarta, Indonesia \\
syukron.abu@ugm.ac.id}
}

\begin{document}

\maketitle

\begin{abstract}
Urban traffic congestion is a common issue that leads to significant economic costs, increased air pollution, and a decline in overall quality of life. Traditional fixed-time traffic signal controllers are often incapable of responding to dynamic traffic flows, further contributing to congestion at key intersections. This paper addresses this challenge by investigating the fundamental policy trade-offs between value-based and policy-based deep reinforcement learning (DRL) at the notoriously congested Pingit Intersection in Yogyakarta, Indonesia. We compare two prominent algorithms: the discrete-action Deep Q-Network (DQN) and the continuous-control Deep Deterministic Policy Gradient (DDPG). A high-fidelity microscopic traffic simulation, calibrated against real-world data collected via CCTV and processed using a fine-tuned YOLOv8 model, serves as the training and evaluation environment. Our findings show that both DRL-based agents outperform the baseline system by a considerable margin, reducing peak-hour mean queue lengths by up to 21\%. The comparative analysis reveals a critical insight: while the DDPG agent excels at maximizing throughput on high-traffic roads, the DQN agent provides a more balanced performance, resulting in greater fairness across the intersection. This research demonstrates that the choice of DRL architecture is a crucial policy decision, quantifying the trade-off between maximizing throughput and ensuring system-wide fairness.
\end{abstract}


\section{Introduction}
Severe urban traffic congestion poses a significant challenge to the daily mobility of city dwellers across the globe \cite{Saadi2025}. This issue is largely driven by the continuous rise in urban populations and the corresponding increase in vehicle ownership. In countries like Indonesia, high population mobility exacerbates traffic conditions in major urban centers, leading to substantial economic losses, environmental degradation, and a diminished quality of life for commuters. This congestion leads not only to delays and driver frustration but also to severe economic and environmental consequences. According to a report from the Ministry of Transportation, economic losses due to traffic congestion in Jakarta reached IDR 65 trillion annually, with other large cities like Semarang and Surabaya facing losses of up to IDR 12 trillion per year \cite{sandi2023kemacetan}. Furthermore, the transportation sector is a major contributor to air pollution, accounting for approximately 50\% of air pollutants in Jakarta \cite{afifa2023jakarta}.

A primary contributor to this problem is the reliance on conventional traffic signal control systems. These systems typically employ pre-timed schedules that are unresponsive to the dynamic nature of real-time traffic flow, a well-documented limitation \cite{papageorgiou2003review}. This operational rigidity frequently results in avoidable delays and excessive vehicle queues, which compromise the overall efficiency of urban transport networks \cite{wei2018intellilight, chu2022real}.

A prominent example of this challenge is the Pingit Intersection in Yogyakarta, Indonesia. This critical junction connects four major roads: Jalan Magelang, Jalan Godean, Jalan Kyai Mojo, and Jalan Diponegoro. It is notorious for its long red-light durations. The incumbent Area Traffic Control System (ATCS) adjusts green light durations based on vehicle volume, but its semi-conventional logic and slow reaction times have prompted public complaints, particularly regarding red-light durations that can extend up to three minutes during peak congestion, leading to excessive waiting times \cite{humas2022lampu, anisa2022viral}.

Addressing the limitations of conventional traffic control necessitates the adoption of more intelligent and adaptive strategies. Among these, reinforcement learning (RL), and specifically deep reinforcement learning (DRL), has emerged as a powerful paradigm for managing complex, dynamic optimization problems such as traffic signal control. By learning decision-making policies through direct interaction with the environment, DRL agents are inherently suited to managing the stochastic and unpredictable nature of urban traffic. This paper contributes to the field by leveraging a direct comparative analysis of two seminal DRL algorithms such as the Deep Q-Network (DQN) and the Deep Deterministic Policy Gradient (DDPG), to investigate a critical policy trade-off in traffic management. Applied to the Pingit Intersection within a high-fidelity simulation, our primary objective is not merely to evaluate the efficacy of each algorithm, but to elucidate the fundamental performance trade-offs inherent to their value-based versus policy-based designs. This investigation provides crucial insights into how algorithmic choices directly impact policy outcomes, such as prioritizing overall throughput versus ensuring equitable service.

\section{Related Work}
Reinforcement learning has become a central paradigm in the effort to create adaptive traffic signal control systems \cite{haydari2022deep, Saadi2025}. Early explorations in this domain frequently relied on tabular Q-learning methods. However, the scalability of such approaches is limited by the curse of dimensionality, rendering them impractical for the large and complex state spaces characteristic of real-world traffic scenarios \cite{wei2018intellilight}. The integration of deep learning has been instrumental in overcoming this barrier, leading to the development of DRL agents that utilize neural networks to approximate value functions or policies, thereby capably handling high-dimensional inputs \cite{rasheed2020deep}.

A pivotal advancement in this area was the Deep Q-Network (DQN) algorithm, which successfully merged Q-learning with deep neural networks \cite{mnih2015human}. This framework has been widely adapted for traffic signal management. For example, work by \cite{sutisna2022deep} demonstrated marked improvements in traffic efficiency using a DQN-based model. Similarly, \cite{haddad2022new} introduced a Double DQN (DDQN) variant to address the overestimation bias inherent in standard DQN, achieving significant decreases in both vehicle wait times and queue lengths. These findings underscore the suitability of value-based methods like DQN for control problems defined by discrete action spaces, such as choosing among a set of predefined traffic phases.

However, many control tasks in the real world, including the precise timing of green light durations, are more naturally expressed with continuous action spaces. Policy gradient methods are generally more adept in these domains. Specifically, the Deep Deterministic Policy Gradient (DDPG) algorithm, a model-free, actor-critic approach, is engineered for environments with continuous actions \cite{lillicrap2015continuous}. Although DDPG has been applied less frequently than DQN in traffic control research, it offers compelling theoretical benefits for achieving fine-grained signal adjustments. In a related study, Proximal Policy Optimization (PPO) was employed to manage traffic signals within a calibrated simulation of Aachen, Germany, resulting in a 41\% improvement in average traffic speed \cite{koch2023adaptive}.

The scope of research in this field extends beyond the control of isolated intersections. Comprehensive reviews show a growing trend towards Multi-Agent Reinforcement Learning (MARL), where intersections are modeled as cooperative agents to facilitate network-wide coordination \cite{kolat2023multi, rasheed2020deep}. Methodologies for state representation have also advanced significantly. While this study utilizes queue lengths for its state vector, more sophisticated approaches leverage direct image-based inputs from cameras \cite{genders2016using} or represent the traffic system as a graph, employing Graph Neural Networks (GNNs) to effectively model complex spatio-temporal relationships \cite{wei2018intellilight}. Another critical research dimension is reward engineering; although minimizing queue length is a common objective, alternative reward functions have been designed to incorporate other important metrics such as vehicle delay, emissions, or fairness, thereby steering the agent's behavior toward different high-level policy goals \cite{schumacher2023challenges}. However, it is less explored how fundamental architectural differences between DRL paradigms inherently influence these policy outcomes, even under a simple, standardized reward signal. Our research addresses this gap by presenting a real-world-calibrated benchmark that isolates this variable. By doing so, we provide a distinct analysis of how the choice between a discrete, value-based approach (DQN) and a continuous, policy-based approach (DDPG) is itself a determining factor in the trade-off between system-wide fairness and throughput maximization.

\section{Methodology}

\subsection{Data Acquisition and Preprocessing}
\begin{figure}[tb!]
\centering
\includegraphics[width=0.8\linewidth]{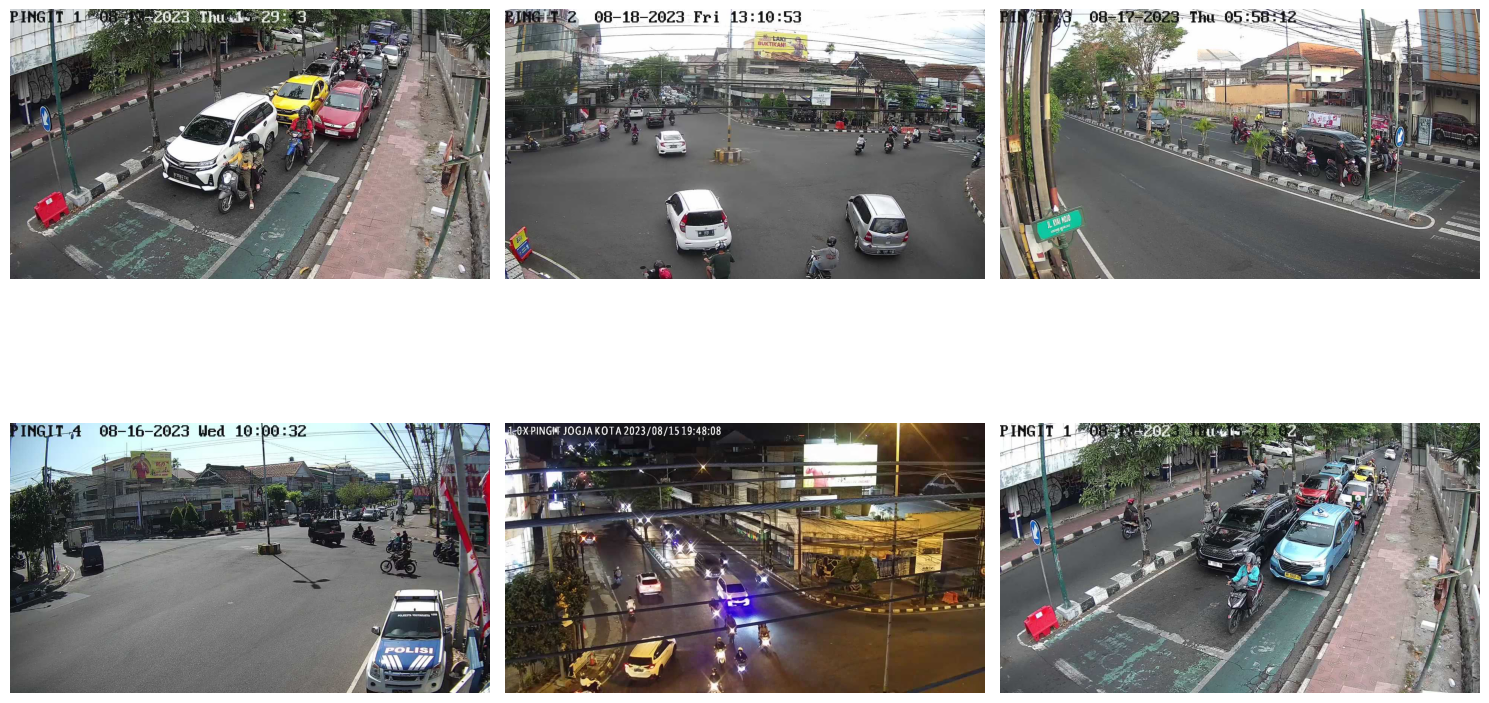}
\caption{Sample visualizations from public CCTV cameras at the Pingit Intersection used for data acquisition.}
\label{fig:cctv}
\end{figure}

The study focuses on the Pingit Intersection as a representative case of urban traffic challenges. Traffic data were obtained through video recordings from five public CCTV cameras operating for three days (August $\text{15}^{\text{th}}$ to $\text{18}^{\text{th}}$, 2023). Fig. \ref{fig:cctv} shows sample images from the cameras, which provided a clear view of the intersection for monitoring traffic flow.

To extract quantitative data, we automated vehicle counting using YOLOv8, a computationally efficient, high-performance object detection model \cite{yolov8}. To achieve high accuracy, the pre-trained YOLOv8 model was fine-tuned on a custom dataset of 5,000 annotated frames extracted from the CCTV footage, achieving a mean Average Precision (mAP) of 0.92 on a held-out test set. This process produced high-fidelity traffic flow counts, providing an empirical basis for our simulation calibration.

\subsection{Microscopic Traffic Simulation Environment}
\begin{figure}[tb!]
\centering
\includegraphics[width=0.8\linewidth]{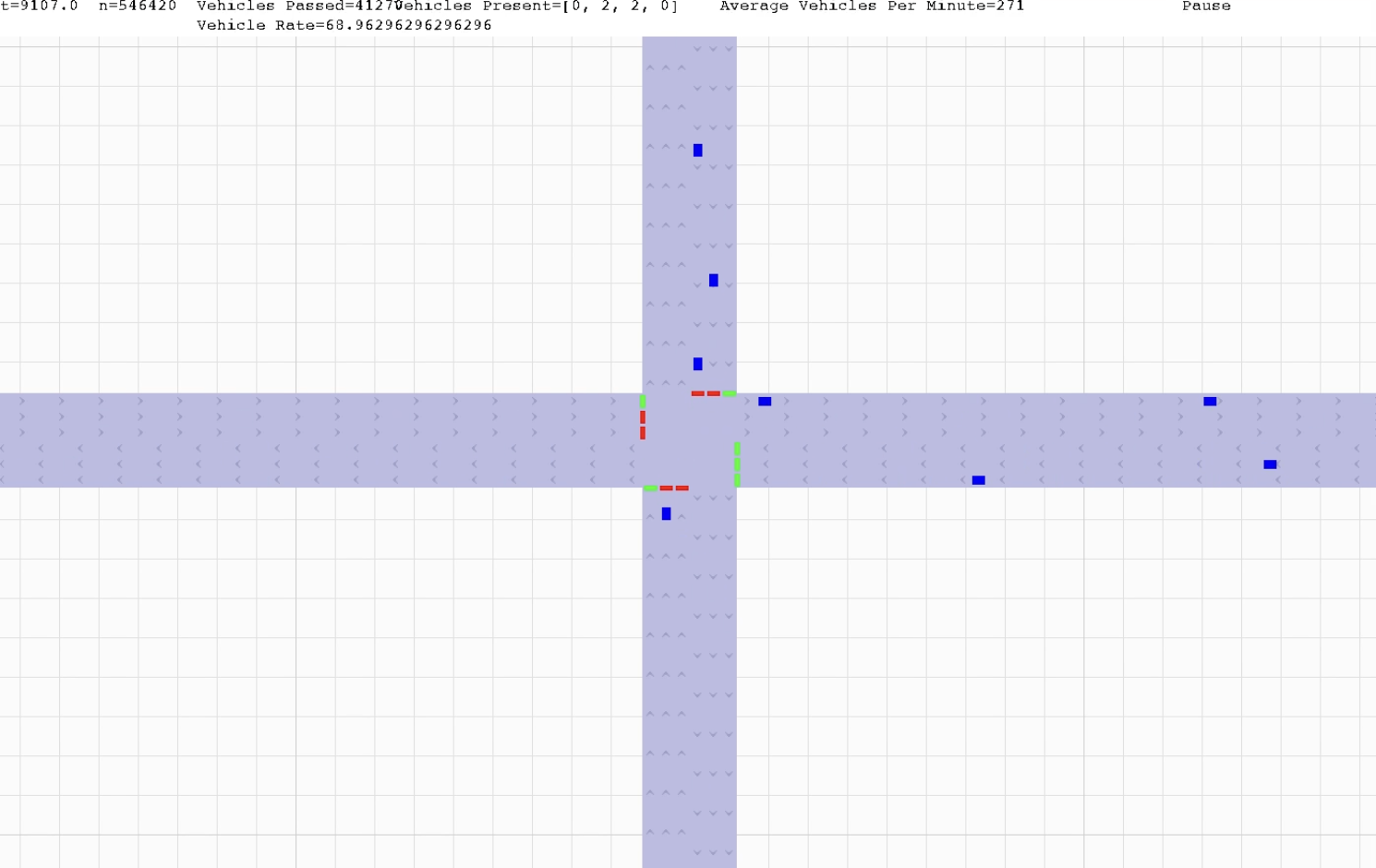}
\caption{Microscopic simulation of a four-way intersection used for reinforcement learning training.}
\label{fig:sim-prev}
\end{figure}

A high-fidelity simulation environment is a prerequisite for training an effective reinforcement learning agent. We developed a microscopic traffic model of the Pingit Intersection using the SUMO (Simulation of Urban MObility) platform. In this model, the longitudinal movement of each vehicle is dictated by the Intelligent Driver Model (IDM), a widely adopted car-following model that computes a vehicle's acceleration \cite{treiber2000, zhou2025twenty}. The acceleration, $\dot{u}$, is given by:
\begin{equation}
    \dot{u}(u, \Delta u, d) = \alpha_{\text{max}} \left[ 1 - \left(\frac{u}{u_{\text{des}}}\right)^\delta - \left(\frac{d^*(u, \Delta u)}{d}\right)^2 \right]
\end{equation}
where $u$ is the vehicle's current speed, $u_{\text{des}}$ is its desired speed, $d$ is the bumper-to-bumper distance to the lead vehicle, and $\delta$ is the acceleration exponent. The desired gap, $d^*$, is defined as:
\begin{equation}
    d^*(u, \Delta u) = d_{\text{min}} + u\tau + \frac{u\Delta u}{2\sqrt{\alpha_{\text{max}}\beta_{\text{comf}}}}
\end{equation}
Here, $d_{\text{min}}$ is the minimum stationary gap, $\tau$ is the safe time headway, $\alpha_{\text{max}}$ is the maximum acceleration, and $\beta_{\text{comf}}$ is the comfortable deceleration rate. The IDM is renowned for its capacity to replicate complex, emergent traffic phenomena. To maintain computational tractability, we made several standard simplifications: lane-changing behavior was disabled, road obstructions were omitted, and all vehicles were modeled with uniform characteristics. While these assumptions are common in traffic modeling, we acknowledge they create a gap to reality, particularly in heterogeneous traffic environments like those in Indonesia, where motorcycles exhibit unique driving behaviors. A visualization of the simulation is provided in Fig.~\ref{fig:sim-prev}.

\subsection{Simulation Calibration and Baseline Definition}
\begin{enumerate}
    \item Calibration: To ensure the simulation's fidelity to real-world conditions, we calibrated its parameters against the collected traffic data. This involved a grid search over key IDM parameters ($\tau, \alpha_{\text{max}}, \beta_{\text{comf}}$) to minimize the Root Mean Square Error (RMSE) between observed and simulated vehicle counts, aggregated over 5-minute intervals.
    \item Baseline Definition: A robust fixed-time controller was established as a performance baseline. The signal timing plan (cycle length, phase splits, and offsets) for this controller was optimized using the average traffic volumes recorded during peak and off-peak periods, representing a well-configured, conventional traffic management strategy for fair comparison.
\end{enumerate}

\subsection{Reinforcement Learning Model Design}
\begin{figure}[tb!]
\centering
\includegraphics[width=0.45\linewidth]{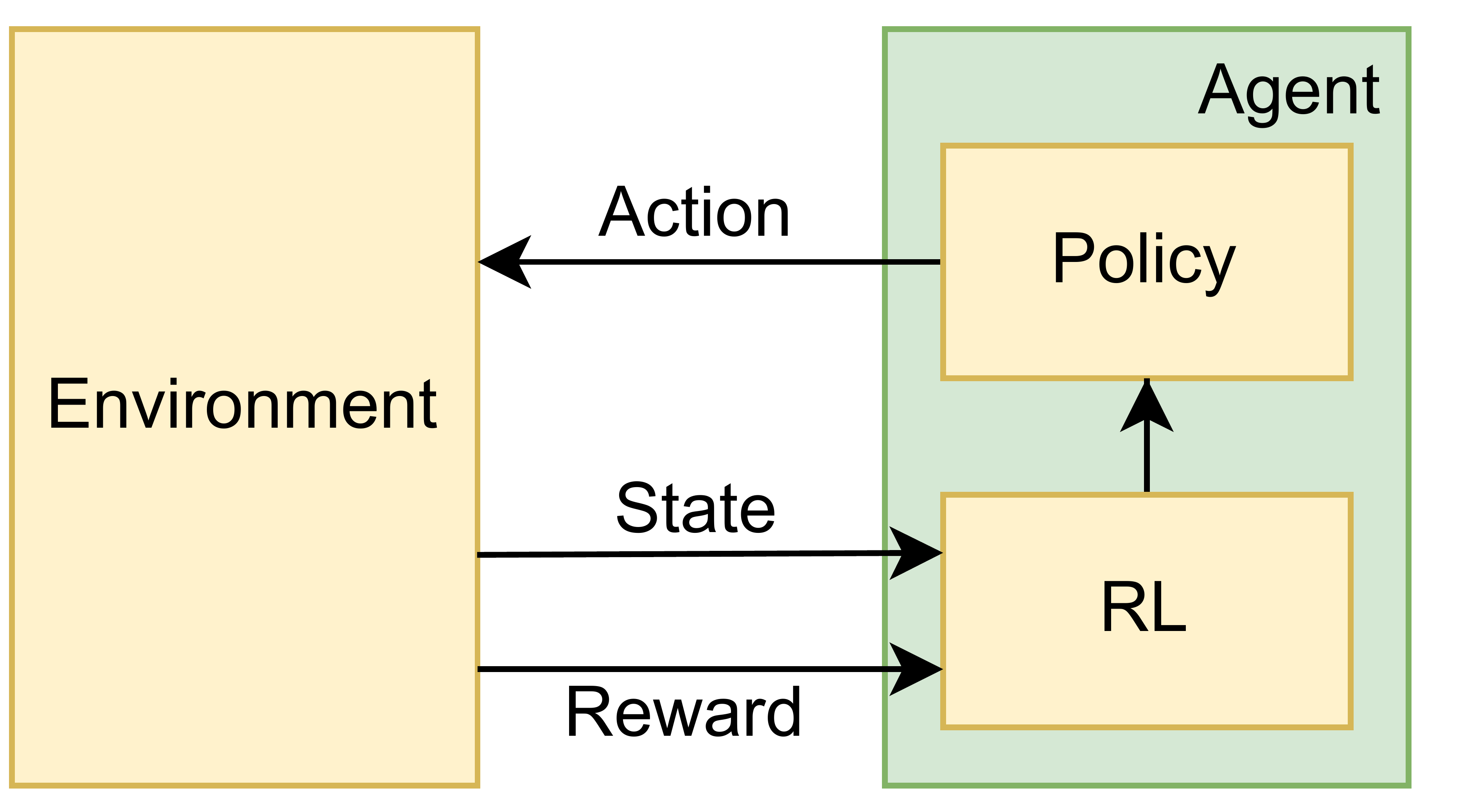}
\caption{Illustration of the interaction loop between the reinforcement learning agent and the traffic simulation environment. }
\label{fig:dqn_model}
\end{figure}

The traffic signal control task is formulated as a Markov Decision Process (MDP), which is formally described by the tuple $(\mathcal{S}, \mathcal{A}, \mathcal{P}, \mathcal{R}, \gamma)$. In this formulation, $\mathcal{S}$ denotes the state space, $\mathcal{A}$ represents the action space, $\mathcal{P}$ is the state transition model implicitly defined by the simulator, $\mathcal{R}$ is the reward function, and $\gamma$ is the discount factor for future rewards. The agent-environment interaction loop is depicted in Fig.~\ref{fig:dqn_model}.

The principal components of our MDP are specified as follows:
\begin{enumerate}
    \item State Space $\mathcal{S}$: The state at timestep $t$, denoted $s_t \in \mathcal{S}$, is a vector that combines the number of queued vehicles on each of the $N$ approaching lanes with a one-hot encoding of the current signal phase. If $\ell_{t,i}$ is the queue length on lane $i$ and $\phi_t$ is the phase vector, the state is $s_t = [\ell_{t,1}, \dots, \ell_{t,N}, \phi_t]$.
    \item Action Space $\mathcal{A}$: The action space is defined differently for each agent:
        \begin{enumerate}
            \item For DQN, the action space $\mathcal{A}_{\text{DQN}}$ is discrete, where an action $a \in \{0, \dots, M-1\}$ corresponds to selecting one of $M=4$ predefined signal phases, each providing a protected right-of-way to a primary approach.
            \item For DDPG, the action space $\mathcal{A}_{\text{DDPG}}$ is continuous, defined over the interval $[t_{\text{min}}, t_{\text{max}}] =$ seconds. An action $a \in \mathbb{R}$ sets the green light duration for the next phase, which is succeeded by a fixed 3-second yellow interval.
        \end{enumerate}
    \item Reward Function $\mathcal{R}$: To incentivize the reduction of traffic congestion, the immediate reward signal, $\rho_t$, is defined as the negative sum of queue lengths across all $N$ lanes following the execution of an action.
    \begin{equation}
        \rho_t = \mathcal{R}(s_t, a_t) = -\sum_{i=1}^{N} \ell_{t+1, i}
    \end{equation}
    This reward metric was chosen as it is a direct and widely-adopted proxy for traffic congestion \cite{wei2018intellilight, haydari2022deep}. While more complex reward functions incorporating other metrics exist \cite{schumacher2023challenges}, this simple, unified signal was intentionally chosen to isolate the analysis. Doing so ensures that the observed trade-offs between throughput and fairness are attributable to the core architectural differences between DQN and DDPG, rather than confounding effects from the reward structure itself.
\end{enumerate}

\subsubsection{Deep Q-Network (DQN)}
The DQN algorithm aims to learn the optimal action-value function, $Q^*(s, a)$, which represents the maximum expected discounted future reward obtainable from state $s$ by taking action $a$.
\begin{equation}
Q^*(s, a) = \max_{\pi} \mathbb{E} \left[ \sum_{k=0}^{\infty} \gamma^k \rho_{t+k} \,\middle|\, s_t = s,\, a_t = a,\, \pi \right]
\end{equation}
This function is approximated by a neural network, $Q(s, a; \omega)$, with weights $\omega$. The network is trained by minimizing the mean squared error (MSE) loss on samples drawn from an experience replay buffer $\mathcal{D}$.
\begin{equation}
    L_i(\omega_i) = \mathbb{E}_{(s,a,\rho,s') \sim \mathcal{D}} \left[ \left( y_i - Q(s, a; \omega_i) \right)^2 \right]
\end{equation}
The target value, $y_i$, is generated using a separate, periodically updated target network with weights $\hat{\omega}_i$.
\begin{equation}
    y_i = \rho + \gamma \max_{a'} Q(s', a'; \hat{\omega}_i)
\end{equation}

\subsubsection{Deep Deterministic Policy Gradient (DDPG)}
DDPG is an off-policy, actor-critic algorithm designed for continuous action spaces. It concurrently learns a deterministic policy $\pi(s; \omega^\pi)$ (the actor) and an action-value function $Q(s, a; \omega^Q)$ (the critic). The critic is trained by minimizing a loss function analogous to that of DQN:
\begin{equation}
    L(\omega^Q) = \mathbb{E}_{(s,a,\rho,s') \sim \mathcal{D}} \left[ (y - Q(s, a; \omega^Q))^2 \right]
\end{equation}
where the target $y$ is computed using target networks for both the actor ($\pi'$) and the critic ($Q'$).
\begin{equation}
    y = \rho + \gamma Q'(s', \pi'(s'; \hat{\omega}^{\pi}); \hat{\omega}^{Q})
\end{equation}
The actor network is updated by ascending the policy gradient, which is derived using the chain rule on the expected return objective $J(\omega^\pi)$.
\begin{equation}
\nabla_{\omega^\pi} J \approx \mathbb{E}_{s \sim \mathcal{D}} \left[ \nabla_a Q(s, a; \omega^Q)|_{a=\pi(s; \omega^\pi)} \nabla_{\omega^\pi} \pi(s; \omega^\pi) \right]
\end{equation}
The target networks are updated via a soft update rule, governed by a parameter $\tau \ll 1$.
\begin{align}
    \hat{\omega}^{Q} &\leftarrow \tau \omega^Q + (1-\tau)\hat{\omega}^{Q} \\
    \hat{\omega}^{\pi} &\leftarrow \tau \omega^\pi + (1-\tau)\hat{\omega}^{\pi}
\end{align}

\subsection{Performance Evaluation Metrics}
To assess agent performance, we employed three standard key performance indicators from the transportation systems literature \cite{Saadi2025}:
\begin{enumerate}
    \item Average Queue Length (vehicles): The time-averaged count of all vehicles queued at the intersection.
    \item Average Vehicle Delay (seconds): The mean duration for which vehicles are either stationary or moving below a predefined low-speed threshold.
    \item Total Throughput (vehicles/hour): The aggregate number of vehicles that successfully traverse the intersection within an hour.
\end{enumerate}

\subsection{Hyperparameter Configuration}
For both DQN and DDPG agents, we adopted a consistent network architecture comprising two fully connected hidden layers with 256 neurons each, activated using ReLU nonlinearities. Optimization was performed using the Adam optimizer. For DQN, the learning rate was fixed at $1 \times 10^{-4}$, whereas DDPG employed a learning rate of $1 \times 10^{-4}$ for the actor and $1 \times 10^{-3}$ for the critic. In both cases, we used a discount factor of $\gamma = 0.99$, a replay buffer size of 50,000 transitions, and a mini-batch size of 64. 

Exploration in DQN was handled via an $\epsilon$-greedy strategy, where $\epsilon$ decayed from $1.0$ to $0.05$ with a factor of $0.995$ per episode. For DDPG, exploration noise followed an Ornstein–Uhlenbeck process \cite{uhlenbeck1930theory} with parameters $\theta=0.15$ and $\sigma=0.2$. Target network updates were performed via hard updates every 200 steps for DQN, while DDPG employed soft updates with a polyak coefficient of $\tau=0.005$.

\section{Results and Discussion}
To evaluate the DRL models, we compared the performance of DQN and DDPG against the fixed-time Baseline across two periods: high-congestion peak hours (06:00–09:00) and lighter off-peak hours (13:00–16:00). During training, both DRL agents demonstrated stable learning dynamics, with average rewards per episode converging, indicating that the policies successfully learned effective control strategies. The comprehensive queue length statistics for both periods are presented in Table~\ref{tab:queue_stats_combined}.

\begin{table*}[tb!]
\centering
\caption{Queue Statistics per Approach for Peak and Off-Peak Hours. Mean values for DRL agents are shown with their p-value from a two-sample t-test against the Baseline. Bold indicates the best-performing model for each road.}
\label{tab:queue_stats_combined}
\small 
\renewcommand{\arraystretch}{1.1}
\begin{tabular}{l|l|ccc|ccc}
\hline
\multirow{2}{*}{\textbf{Approach Road}} & \multirow{2}{*}{\textbf{Statistic}} & \multicolumn{3}{c|}{\textbf{Peak Hours (06:00--09:00)}} & \multicolumn{3}{c}{\textbf{Off-Peak Hours (13:00--16:00)}} \\ \cline{3-8} 
 & & \textbf{Baseline} & \textbf{DQN} & \textbf{DDPG} & \textbf{Baseline} & \textbf{DQN} & \textbf{DDPG} \\ \hline
\multirow{2}{*}{\textbf{Jl. Kyai Mojo}} & Mean & 134.96 & \textbf{114.83 ($p < 0.001$)} & 123.38 ($p < 0.05$) & 68.21 & 53.88 ($p < 0.001$) & \textbf{51.21 ($p < 0.001$)} \\
 & Std Dev & 135.52 & 122.02 & 123.23 & 64.21 & 55.55 & 65.14 \\ \hline
\multirow{2}{*}{\textbf{Jl. Magelang}} & Mean & 117.21 & 112.58 ($p = 0.385$) & \textbf{105.75 ($p < 0.05$)} & 61.13 & \textbf{48.79 ($p < 0.01$)} & 51.29 ($p < 0.05$) \\
 & Std Dev & 123.66 & 122.48 & 119.86 & 60.30 & 58.68 & 56.05 \\ \hline
\multirow{2}{*}{\textbf{Jl. Diponegoro}} & Mean & 157.38 & 132.63 ($p < 0.001$) & \textbf{124.54 ($p < 0.001$)} & \textbf{80.58} & 83.83 ($p = 0.505$) & 87.00 ($p = 0.158$) \\
 & Std Dev & 141.85 & 117.23 & 113.01 & 64.85 & 71.17 & 69.05 \\ \hline
\multirow{2}{*}{\textbf{Jl. T. Pelajar}} & Mean & 37.13 & \textbf{28.58 ($p < 0.001$)} & 33.83 ($p = 0.123$) & \textbf{18.50} & 20.54 ($p = 0.289$) & 22.25 ($p = 0.067$) \\
 & Std Dev & 36.75 & 35.61 & 36.14 & 21.20 & 26.70 & 27.58 \\ \hline
\end{tabular}
\renewcommand{\arraystretch}{1}
\end{table*}

\begin{figure}[tb!]
\centering
\includegraphics[width=0.8\linewidth]{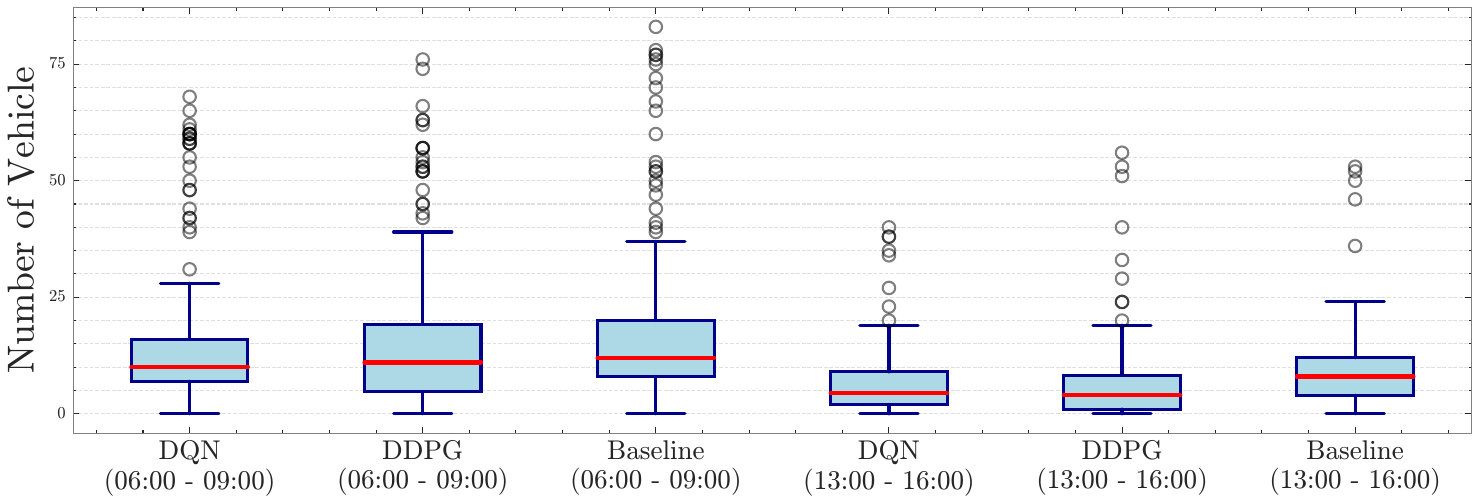}
\caption{Box plot comparison of queue lengths for Jalan Kyai Mojo.}
\label{fig:boxplots-kyaimojo}
\end{figure}

\begin{figure}[tb!]
\centering
\includegraphics[width=0.8\linewidth]{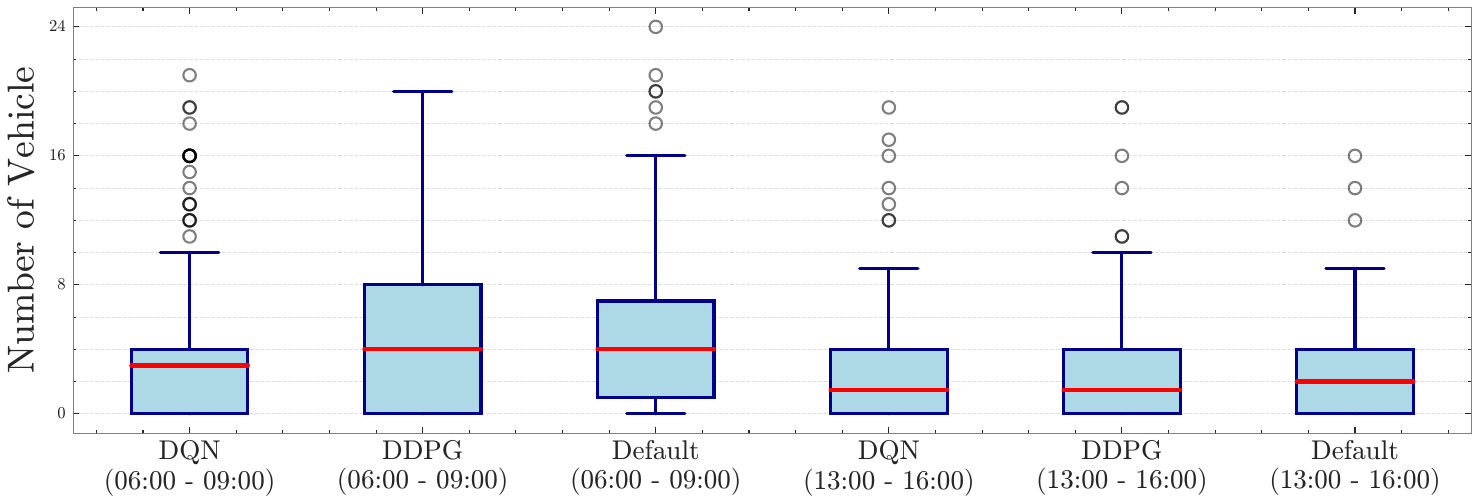}
\caption{Box plot comparison of queue lengths for Jalan Tentara Pelajar.}
\label{fig:boxplots-tentara-pelajar}
\end{figure}

\begin{figure}[tb!]
\centering
\includegraphics[width=0.8\linewidth]{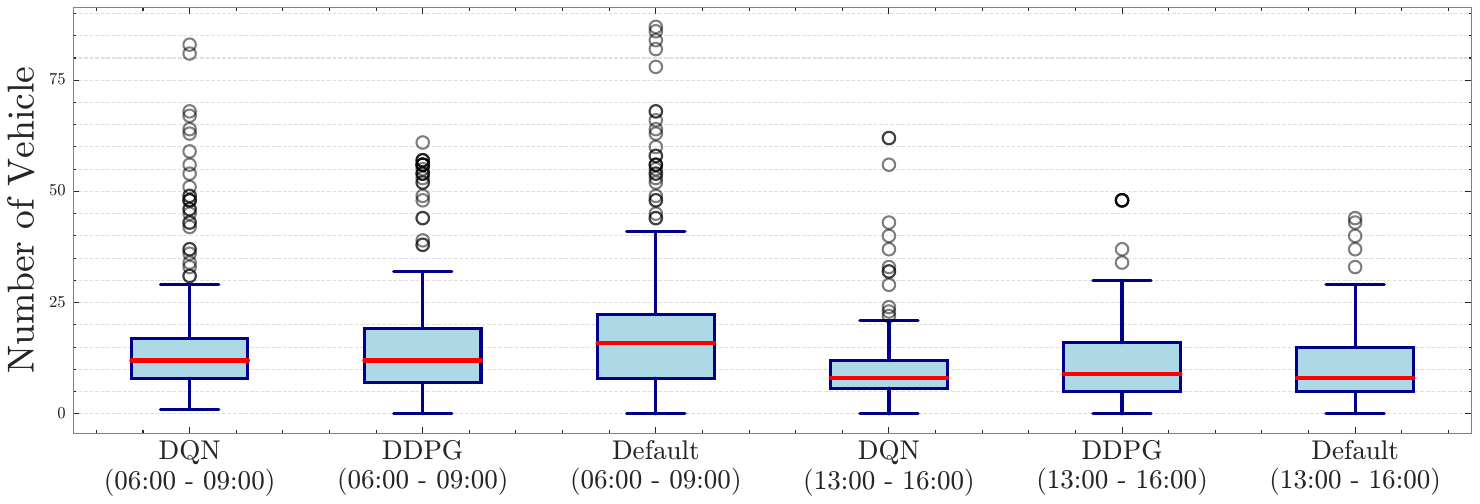}
\caption{Box plot comparison of queue lengths for Jalan Diponegoro.}
\label{fig:boxplots-diponegoro}
\end{figure}

\begin{figure}[tb!]
\centering
\includegraphics[width=0.8\linewidth]{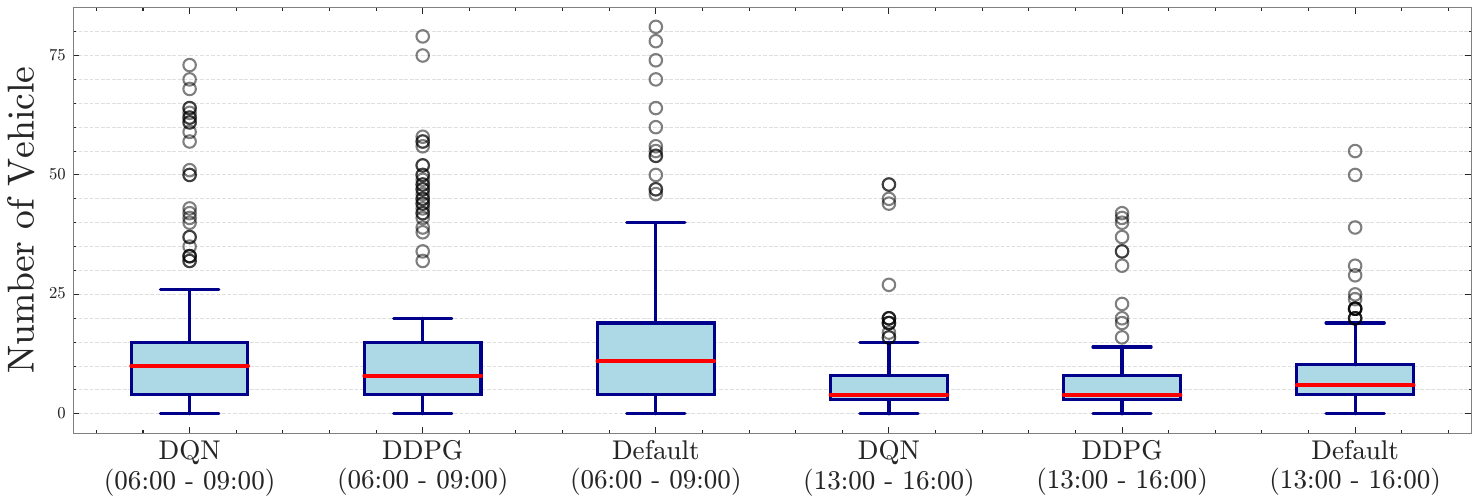}
\caption{Box plot comparison of queue lengths for Jalan Magelang.}
\label{fig:boxplots-magelang}
\end{figure}

During peak hours, both DQN and DDPG substantially outperformed the fixed-time controller. Box plots in Figs.~\ref{fig:boxplots-kyaimojo}-\ref{fig:boxplots-magelang} visualize these queue length distributions. On high-volume roads like Jalan Diponegoro, DDPG achieved the most significant reduction, dropping the mean queue from 157.38 to 124.54 vehicles (a 20.9\% reduction, $p < 0.001$). This aligns with DDPG’s strength in continuous control, enabling fine-tuned adjustments for major arteries. Conversely, DQN excelled on feeder roads. On Jalan Tentara Pelajar, DQN reduced the average queue to 28.58 vehicles, a 23\% improvement over the baseline ($p < 0.001$). As seen in Fig.~\ref{fig:boxplots-tentara-pelajar}, DQN also achieved a tighter distribution, indicating lower and more consistent congestion. This illustrates how DQN’s discrete action mechanism promotes fairness, preventing the over-optimization of dominant flows.

On high-volume roads like Jalan Diponegoro and Jalan Magelang, DDPG achieved the most significant reductions. On Jalan Diponegoro, the mean queue dropped from 157.38 to 124.54 vehicles, a 20.9\% reduction that is statistically significant ($p < 0.001$, two-sample t-test). This aligns with DDPG's strength in continuous control, enabling fine-tuned adjustments for major arteries. Conversely, DQN excelled on feeder roads. On Jalan Tentara Pelajar, DQN reduced the average queue to 28.58 vehicles, a 23\% improvement over the baseline ($p < 0.01$). As seen in Fig.~\ref{fig:boxplots-tentara-pelajar}, DQN also achieved a tighter distribution, indicating lower and more consistent congestion. This illustrates how DQN’s discrete action mechanism promotes fairness, preventing the over-optimization of dominant flows.

The trade-off between the two agents is further illuminated by analyzing vehicle delay and throughput metrics during peak hours (Table~\ref{tab:peak_metrics}). The DDPG agent, by aggressively prioritizing major roads, achieved the highest total intersection throughput (5,210 vehicles/hr). However, this came at the cost of significantly increased average delay on the minor Jalan T. Pelajar. In contrast, the DQN agent achieved a slightly lower total throughput (4,950 vehicles/hr) but maintained more equitable service, preventing excessive delays on any single approach. This highlights the price of fairness, such as DQN sacrifices some overall efficiency for balanced performance, while DDPG optimizes for total flow, potentially at the expense of fairness.

\begin{table}[tb!]
\centering
\caption{Delay and Throughput Metrics during Peak Hours (06:00--09:00)}
\label{tab:peak_metrics}
\renewcommand{\arraystretch}{1.1}
\begin{tabular}{@{}lccc@{}}
\hline
\textbf{Metric} & \textbf{Baseline} & \textbf{DQN} & \textbf{DDPG} \\ \hline
\quad Jl. Kyai Mojo & 65.2 & 55.8 & 59.1 \\
\quad Jl. Magelang & 58.9 & 54.1 & \textbf{51.5} \\
\quad Jl. Diponegoro & 72.4 & 61.3 & \textbf{58.2} \\
\quad Jl. T. Pelajar & 40.1 & \textbf{33.5} & 45.3 \\ \hline
\textbf{Total Throughput (veh/hr)} & 4,125 & 4,950 & \textbf{5,210} \\ \hline
\end{tabular}
\renewcommand{\arraystretch}{1}
\end{table}

During off-peak hours, when traffic flow was lighter, the advantage of learning-based policies narrowed, as shown in Table \ref{tab:queue_stats_combined}. While DRL agents still generally outperformed the baseline on busier roads (e.g., on Jalan Kyai Mojo, both agents achieved reductions with $p < 0.001$), the fixed-time controller was occasionally marginally better on the quietest routes or the DRL improvements were not statistically significant. This suggests that in highly predictable, low-demand scenarios, the complexity of DRL can introduce unnecessary variance, whereas a simple static policy suffices. The benefits of DRL are most pronounced in complex, high-demand environments where dynamic responsiveness is critical.

\section{Conclusion and Future Work}

This paper developed and evaluated two DRL controllers, DQN and DDPG, for the congested Pingit Intersection, demonstrating their ability to significantly reduce vehicle queues and delays compared to a conventional fixed-time system. Our analysis reveals a crucial trade-off between distinct control philosophies rather than a single optimal model. The DDPG agent, with its continuous control, excels at maximizing throughput on high-demand arteries. Conversely, a DQN agent offers a more balanced distribution of green time, ensuring equitable service and preventing the starvation of minor roads. This highlights that the choice of algorithm is fundamentally a policy decision, weighing total vehicle flow against fairness.

Bridging the sim-to-real gap remains the foremost challenge and the primary focus of our future work \cite{Kiran2021Sim2Real}. Our current simulation, while calibrated, made necessary simplifications for tractability, such as disabling lane-changing and using uniform vehicle models, which do not fully capture Indonesia's heterogeneous traffic dynamics. Acknowledging this, future work will proceed on two fronts. First, we will enhance simulation fidelity to more accurately mirror these specific, real-world conditions. Second, we will investigate advanced learning techniques, using domain randomization to train agents resilient to real-world unpredictability \cite{tobin2017domain} and Policy Distillation to transfer knowledge to resource-constrained edge hardware \cite{rusu2015policy}. This structured approach, combined with safety-critical overrides and continual learning frameworks \cite{lesort2020continual}, provides a clear roadmap for real-world deployment. The long-term vision is to expand this work into a Multi-Agent Reinforcement Learning (MARL) framework, enabling coordinated control across a network of intersections to address congestion on a systemic scale.
\bibliographystyle{IEEEtran}
\bibliography{references}

\end{document}